\documentclass[10pt,twocolumn,letterpaper]{article}

\usepackage[OT1]{fontenc}

\usepackage[pagenumbers]{wacv}

\usepackage{tikz}
\usepackage{array}

\newcommand{\movedref}{\cref{app:labels}}

\newcommand{\mns}{\ensuremath{-}}
\newcommand{\pls}{\ensuremath{+}}
\newcommand{\SmN}{S\ensuremath{-}N}
\newcommand{\kap}{\ensuremath{\kappa}}
\newcommand{\fn}[1]{\texttt{#1}}

\definecolor{wacvblue}{rgb}{0.21,0.49,0.74}
\usepackage[pagebackref,breaklinks,colorlinks,allcolors=wacvblue]{hyperref}

\title{Auditing VLM-Written Novelty Labels\\Behind an Agent's Tool-Reuse Measurement}

\newcommand{\eqc}{$^{*}$}%
\author{Jingzi Guo\eqc \quad Ge Jin\eqc \quad Siyang Shao\eqc \quad Yiren Wang\eqc \quad Kefei Yan\eqc \quad Frank F. Yang\eqc \quad Ziyi Yang\eqc\\
Georgia Institute of Technology\\
{\tt\small \{jguo469, gjin45, sshao, ywang4361, kyan66, frank.yang, zyang421\}@gatech.edu}}

\hypersetup{pdfauthor={Jingzi Guo, Ge Jin, Siyang Shao, Yiren Wang, Kefei Yan, Frank F. Yang, Ziyi Yang},pdftitle={Auditing VLM-Written Novelty Labels Behind an Agent's Tool-Reuse Measurement},pdfsubject={},pdfkeywords={}}

\begin{document}
\maketitle
\begingroup
\renewcommand{\thefootnote}{}%
\begin{NoHyper}%
\footnotetext{$^{*}$Equal contribution; authors are listed alphabetically by surname.}%
\end{NoHyper}%
\endgroup
\begin{abstract}
Claims about generalisation rest on splitting a benchmark into familiar and novel items, and foundation models increasingly write such splits.
A model-written split is itself evaluation data: it can be audited, and conclusions may depend on it.
We study one case on ARC-AGI-3, a benchmark of simulated grid games without novelty annotations.
A vision-language model (VLM) labels each level as familiar (S), reconfigured (V), or new (N) from rendered first frames and auxiliary game information.
We freeze the labels for a pre-registered test of whether a multimodal agent reuses its self-written tools more on familiar levels, and audit them with five human annotators who had not seen the labels, a second VLM, and fixed-prompt reruns.
The agent reuses about a quarter of its tools, but whether it prefers familiar levels remains inconclusive under every model label set (77\% vs.\ 78\% with the original labels).
The audit shows that the comparison depends on the labeller: Cohen's \kap{} is 0.27--0.67 between the VLM and a human and 0.15--0.52 between two humans, and the sources disagree mostly on the middle category, which the comparison excludes, so the label source decides which 90 to 147 of 179 cases are compared.
We distil three lessons and three open questions for evaluations that split visual benchmarks with model-written labels.
\end{abstract}

\section{Introduction}
\label{sec:intro}

Agents that write their own tools are judged by what they later do with them~\cite{wang2023voyager,cai2023latm,wang2024trove,ellis2020dreamcoder}.
We study one such agent on ARC-AGI-3~\cite{arc3report}, a benchmark of interactive grid games: an open-weight multimodal model that sees rendered frames and writes Python helper functions while it plays, which its harness keeps available on later levels.
We wanted to know two things about it.
Does it call its old functions again?
And does it do so more on levels that repeat what earlier levels showed, where the functions should still apply, than on levels that bring something new, where they may mislead?

\begin{figure*}[t]
  \centering
  \def\FrameStripW{0.8745\textwidth}%
  \def\FrameLab#1{\makebox[1em][c]{\textbf{#1}}}%
  \def\FrameLabFive#1#2#3#4#5{\FrameLab{#1}\FrameLab{#2}\FrameLab{#3}\FrameLab{#4}\FrameLab{#5}}%
  \begin{tikzpicture}[font=\scriptsize, every node/.style={inner sep=0pt, anchor=base}]
    \node[anchor=south west] (img) at (0,0) {\includegraphics[width=\FrameStripW]{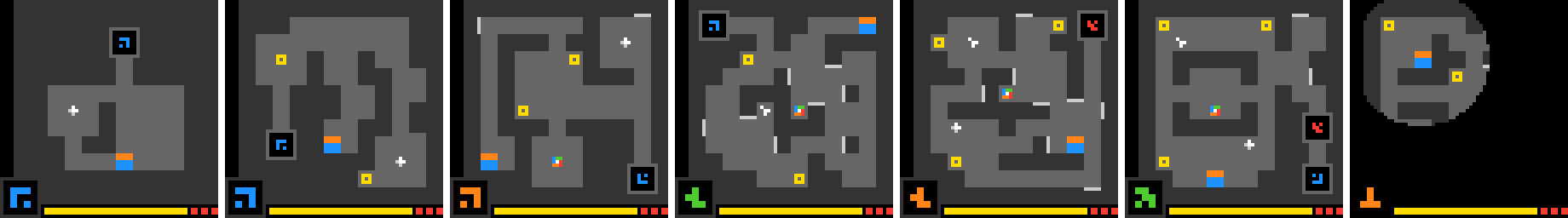}};
    \begin{scope}[x={(img.south east)}, y={(img.north west)},
                  row one/.style={yshift=-7.2pt}, row two/.style={yshift=-15.2pt}, row three/.style={yshift=-23.2pt}]
      \foreach \lev in {1,...,7}
        \node[yshift=2.5pt] at ({(264*\lev-136)/1840},1) {Level \lev};
      \node[row one]   at ({128/1840},0) {First model};
      \node[row two]   at ({128/1840},0) {Second model};
      \node[row three] at ({128/1840},0) {Annotators A--E};
      \foreach \lev/\one/\two/\five in {%
      2/N/N/NNNNN,%
      3/N/N/NNNNN,%
      4/S/V/SSNNN,%
      5/N/S/VSNNV,%
      6/S/V/SVVSS,%
      7/N/N/NNNVV}%
      {
        \node[row one]   at ({(264*\lev-136)/1840},0) {\FrameLab{\one}};
        \node[row two]   at ({(264*\lev-136)/1840},0) {\FrameLab{\two}};
        \node[row three] at ({(264*\lev-136)/1840},0) {\expandafter\FrameLabFive\five};
      }
    \end{scope}
  \end{tikzpicture}
  \caption{First frames of the seven levels of one audited game, in their original colours, with the labels of the first model (original session), the second model (fixed prompt) and the five human annotators (A to E, left to right).
  Relative to the earlier levels, S means only known element types, V known elements in a new configuration, and N a new element type.
  All seven sources call levels~2 and~3 new; on level~4 three say S, three N and one V.
  Game graphics: ARC Prize Foundation~\cite{arc3report}, Apache~2.0 (\cref{app:assets}).}
  \label{fig:frames}
\end{figure*}

The first question needs only the agent's transcripts.
The second needs a split of the levels by novelty, and a split is benchmark metadata: someone has to decide, level by level, what counts as new.
Claims about generalisation usually rest on such splits~\cite{lake2018scan,keysers2020cfq,koh2021wilds,chollet2019measure}.
ARC-AGI-3 ships no such metadata.
Its games are simulated environments in which later levels repeat, recombine or extend what earlier levels introduced (\cref{fig:frames}), and the engine does not say which level introduces something new.
Increasingly the one who decides is a foundation model~\cite{gilardi2023chatgpt}.
Such labels are evaluation data in their own right: they need validation before use~\cite{pangakis2023automated}, and label errors in test sets change which system looks better~\cite{northcutt2021pervasive}.

So a vision-language foundation model (VLM), Claude Opus~5.5, looked at the rendered first frame of every level and, without playing but with automatic hints and game-file counts in context, labelled each level from level~2 on as S (only known elements), V (known elements in a new configuration) or N (a new element type).
The labels were frozen and used in a pre-registered~\cite{nosek2018prereg} measurement of the agent.
We then audited them.
Five human annotators labelled 44 levels without seeing the model's labels.
A second model, GPT-6.2-Sol, labelled all 158 under a fixed prompt, and both models were run under that prompt with and without the automatic hints of the first labelling: five model label sets in all.

\noindent\textbf{How much the agent reuses is measurable.}
This needs no labels: averaged over games, 0.256 of the functions the agent keeps are called on a later level (90\% interval 0.201 to 0.316; 0.215 when pooled), and 0.267 for the unmodified parent configuration.

\noindent\textbf{The label sources differ mostly in the middle.}
The five model label sets use V for 26 to 75 of the 158 levels; where two of them both chose S or N they agree on 96\% to 100\% of the levels.
Between two of the five people, Cohen's \kap{} is 0.15 to 0.52; between a person and the model, 0.27 to 0.67.
Three quarters of their disagreements involve V; two of them who both chose S or N agree on 65\% to 93\% of the levels.

\noindent\textbf{The middle decides what is compared.}
The \SmN{} contrast leaves V out, so the label source sets its sample: 90 to 147 of the 179 level-runs (one level in one play of a game) in which the agent could reuse a function.
The registered difference, 77\% against 78\%, is \mns0.7 points (90\% interval \mns12.4 to \pls13.2), inconclusive.
Across the five model label sets the estimate runs from \mns0.7 to \pls7.5 points.
The design could detect about 19 points: the contrast is imprecise and, through its sample, depends on who labels.

\noindent\textbf{Contributions.}
The data we study are evaluation data: benchmark metadata that a foundation model wrote from rendered images, with game-file counts in context.
We contribute (i) a pre-registered measurement of tool reuse across levels, on one agent configuration and its parent; (ii) a novelty annotation of the public ARC-AGI-3 levels (158 from level~2 on) with its audit by five humans, a second model and fixed-prompt reruns; and (iii) three lessons and three open questions for evaluations split by model-written labels.

\noindent\textbf{Related work.}
Wu~\etal~\cite{wu2026tracing} found that a coding agent on ARC-AGI-3 rarely reuses its scripts across task boundaries, without a novelty split, and Liu~\etal~\cite{liu2026humans} annotate mechanism triggers on the same games.
As in work on human label variation~\cite{aroyo2015truth,plank2022problem}, we read disagreement between label sources as information, not as error.

\section{Benchmark, labels and audit}
\label{sec:labels}

\noindent\textbf{Benchmark.}
The public set of ARC-AGI-3 has 25 games with 183 levels.
An agent is scored by how few actions it needs relative to humans~\cite{arc3report}.

\noindent\textbf{Labels.}
We rendered the first frame of all 183 levels with the official engine, without playing.
Every level from level~2 on (158 levels) received one label relative to the earlier levels of its game:
\begin{itemize}
  \item \textbf{S} (familiar): no element type that earlier levels lacked; only the layout, counts, sizes or parameters change (colours, key shapes and the like);
  \item \textbf{V} (reconfigured): known elements in a new configuration that may change how they are used, for example a mirror axis turning from vertical to horizontal, two chains crossing or a palette gaining colours;
  \item \textbf{N} (new): a new element type or a new global condition, such as a new object, a new interface element or fog.
\end{itemize}
The labels were written by the VLM, Claude Opus~5.5, in one session with no fixed prompt: the three categories are its own, and it wrote the definitions above after the labels (\cref{app:labels}).
It had the rendered first frames of each game, automatically extracted hints (colours and small-object shapes that earlier levels of the game lack) and, from a scan of the game files made shortly before, the number of sprite definitions that each level adds and excerpts of three games' level definitions.
The labels were frozen with the analysis plan, before the measurement data existed.
They split into N 44\%, S 40\% and V 16\%.

\begin{table}[t]
  \centering
  \footnotesize
  \setlength{\tabcolsep}{5pt}
  \begin{tabular}{@{}llcccc@{}}
    \toprule
    & S/V/N & Raw & \kap{} & 90\% interval & S vs N \\
    \midrule
    A & 20/10/14 & 0.68 & 0.50 & [0.31, 0.68] & 29/31 \\
    B & 26/6/12  & 0.55 & 0.27 & [0.12, 0.42] & 24/34 \\
    C & 14/13/17 & 0.64 & 0.44 & [0.24, 0.60] & 26/29 \\
    D & 14/4/26  & 0.82 & 0.67 & [0.49, 0.86] & 35/37 \\
    E & 10/13/21 & 0.66 & 0.46 & [0.29, 0.62] & 26/30 \\
    \midrule
    Majority & 16/3/16 & 0.80 & 0.64 & [0.50, 0.74] & 28/31 \\
    \bottomrule
  \end{tabular}
  \caption{Human audit on 44 levels from 7 games: annotators A to E against the model, whose S/V/N counts are 16/4/24.
  \kap{}: unweighted Cohen's kappa~\cite{cohen1960kappa} with a 90\% game-bootstrap interval.
  S vs N: agreement where both chose S or N.
  Majority: the label of at least three annotators (35 levels).}
  \label{tab:audit}
\end{table}

\noindent\textbf{Human audit.}
Five of the authors, A to E, each labelled the same 44 levels: all levels from level~2 on in seven games drawn with a fixed seed.
They saw the first frames and the definitions above, not the model's labels or its hints (\cref{app:labels}).
A and B saw original colours and each level's human action count; C, D and E, two weeks later, saw muted colours, no counts and the definitions in English translation.
The comparison was specified before their labels existed, and no label was changed afterwards.
We treat no label set as the reference: the audit measures agreement.

\Cref{tab:audit} gives the agreement with the model: \kap{} runs from 0.27 to 0.67.
Between annotators, \kap{} ranges from 0.15 to 0.52 (\cref{tab:pairs} in \cref{app:labels}). Fleiss' \kap{}~\cite{fleiss1971measuring} is 0.33 [0.22, 0.41] across all five.
The model is not the outlier: its \kap{} with four of the five annotators is above the median of the human pairs (0.35), and it has the same label as the annotators on all 12 levels where the five agree.
A majority label exists for 35 of the 44 levels, and the model matches it on 28.
Against the first two annotators alone the model's 24 N labels looked like over-calling (they gave 14 and 12); the three who labelled later gave 17, 26 and 21.

\noindent\textbf{Where the sources differ.}
Most disagreements that involve a person are about V: 52 of the 73 between the model and an annotator, and 144 of the 189 between two annotators.
The ends move too: two annotators who both chose S or N agree on 65\% to 93\% of the levels, and the model and an annotator on 71\% to 95\%.
The models differ almost only in V.
Besides its original session, the first model labelled all 158 levels under a fixed prompt with the written definitions, with its hints and without, and so did a second model, GPT-6.2-Sol.
These five label sets use V for 26, 50, 44, 75 and 73 levels; 408 of the 425 disagreements between two of them involve V, and where two both chose S or N they agree on 96\% to 100\% of the levels (\movedref).

On the 18 audited levels that show a colour earlier levels of the game lack, which by the definitions does not by itself make a level N, the original labels call all 18 N, the two models' fixed-prompt runs 17 and 15 with or without the hints, and the five annotators 11, 8, 11, 17 and 15.

\section{Agent and pre-registered measurement}
\label{sec:measure}

\noindent\textbf{Agent.}
The measured agent is the open-weight multimodal model Qwen3.8-Flash-Next, 4-bit quantised, in a public harness~\cite{franzen2026m2} built on the Duck harness~\cite{tufa2026duck}.
Each game is one long conversation.
The agent sees the board as an upscaled image with frame differences and calls a Python tool that can inspect the board and take actions.
The harness keeps the functions the agent defines available on later turns and lists them by signature in each turn's prompt (\cref{app:parser}).
The measured configuration adds two small changes (\cref{app:parent}).

\noindent\textbf{Data.}
The configuration played the 25 public games twice, offline (4.15 GPU-hours): 50 game-runs, a game-run being one game played once.
The frozen analysis ran once (\cref{app:prereg}).
As a pre-registered replication we ran the same code on the harness author's own public runs of the unmodified parent configuration (25 games $\times$ 4 passes; 24 games have data); the two data sets share the games, the labels and the parser.

\noindent\textbf{Units.}
A frozen parser reads each transcript once (\cref{app:parser}).
A function is \emph{kept} when the harness lists it as retained, and \emph{eligible} if it was defined before the last level the run reached.
A \emph{level-run} is one level in one game-run. It is an \emph{opportunity level} if it is level~2 or later and starts with at least one kept function, and it shows \emph{uptake} if the agent calls such a function there before redefining it.

\noindent\textbf{Measures and frozen rules.}
\emph{U1}, the reuse share, is the share of eligible kept functions that are ever called on a later level, averaged over games.
Its verdict is \emph{rarely reused} if the interval's upper end is below 0.25, \emph{commonly reused} if its lower end is above 0.50, and \emph{intermediate} otherwise.
\emph{U2}, selectivity, is uptake on S opportunity levels minus uptake on N opportunity levels, each pooled over games: a kept tool should still apply on S levels and may mislead on N levels~\cite{liew2026aera,lehmann2026tycho}.
U2 is \emph{selective} if the lower end is above 0 and \emph{reverse} if the upper end is below 0; otherwise it is \emph{no meaningful selectivity} if the upper end is below 0.10, and \emph{inconclusive} if not.
Intervals are 90\% game-bootstrap intervals; the data floors are 8 games and, for U2, 15 opportunity levels in each of S and N.
Thresholds and floors were fixed on 2026-10-26, before the measurement run existed and before the parent runs were analysed (\cref{app:prereg}).
Two registered sensitivity analyses, T1 and T2, repeat U1 and U2 without the effect of involuntary clearing: a sandbox timeout empties the table of kept functions.

\section{Results}
\label{sec:results}

\begin{table}[t]
  \centering
  \footnotesize
  \setlength{\tabcolsep}{3.5pt}
  \begin{tabular}{@{}lrll@{}}
    \toprule
    Measure & Est. & 90\% interval & Verdict \\
    \midrule
    \multicolumn{4}{@{}l}{\emph{Measured configuration (25 games $\times$ 2 passes)}} \\
    U1 reuse share      & 0.256     & [0.201, 0.316]         & intermediate \\
    T1 (survivors)      & 0.267     & [0.211, 0.329]         & intermediate \\
    U2 \SmN{} uptake    & \mns0.007 & [\mns0.124, \pls0.132] & inconclusive \\
    T2 (no clearing)    & \mns0.004 & [\mns0.137, \pls0.168] & inconclusive \\
    \midrule
    \multicolumn{4}{@{}l}{\emph{Parent configuration (24 games $\times$ 4 passes)}} \\
    U1 reuse share      & 0.267     & [0.229, 0.304]         & intermediate \\
    T1 (survivors)      & 0.289     & [0.250, 0.326]         & intermediate \\
    U2 \SmN{} uptake    & \pls0.042 & [\mns0.037, \pls0.121] & inconclusive \\
    T2 (no clearing)    & \pls0.036 & [\mns0.053, \pls0.122] & inconclusive \\
    \bottomrule
  \end{tabular}
  \caption{Pre-registered measures with 90\% game-bootstrap intervals and the verdicts of the frozen rules.
  T1 is U1 over functions that survive to a later level; T2 is U2 on levels without involuntary loss of kept functions.}
  \label{tab:measures}
\end{table}

\noindent\textbf{Verdicts.}
All data floors are met: 25 games, with 79 S and 68 N opportunity levels.
U1 is intermediate: averaged over games, about a quarter of the eligible kept functions are called again on a later level.
U2 is inconclusive.
Its interval contains both 0 and \pls0.10, so we state the rates and the interval and make no claim about selectivity.
T1, T2 and the parent configuration give the same verdicts (\cref{tab:measures}).

\noindent\textbf{What the agent does.}
In the 50 game-runs the agent defined 1,956 functions; 885 were eligible and 190 were reused (0.215 pooled).
Uptake was 0.772 on S level-runs (79), 0.779 on N (68) and 0.594 on V (32); under the four fixed-prompt label sets the V rate is 0.68 to 0.74.
In the cases we drew by a fixed rule, the reused functions read the board, for example by locating single-pixel markers, rather than solved the level (\cref{app:descriptive}).

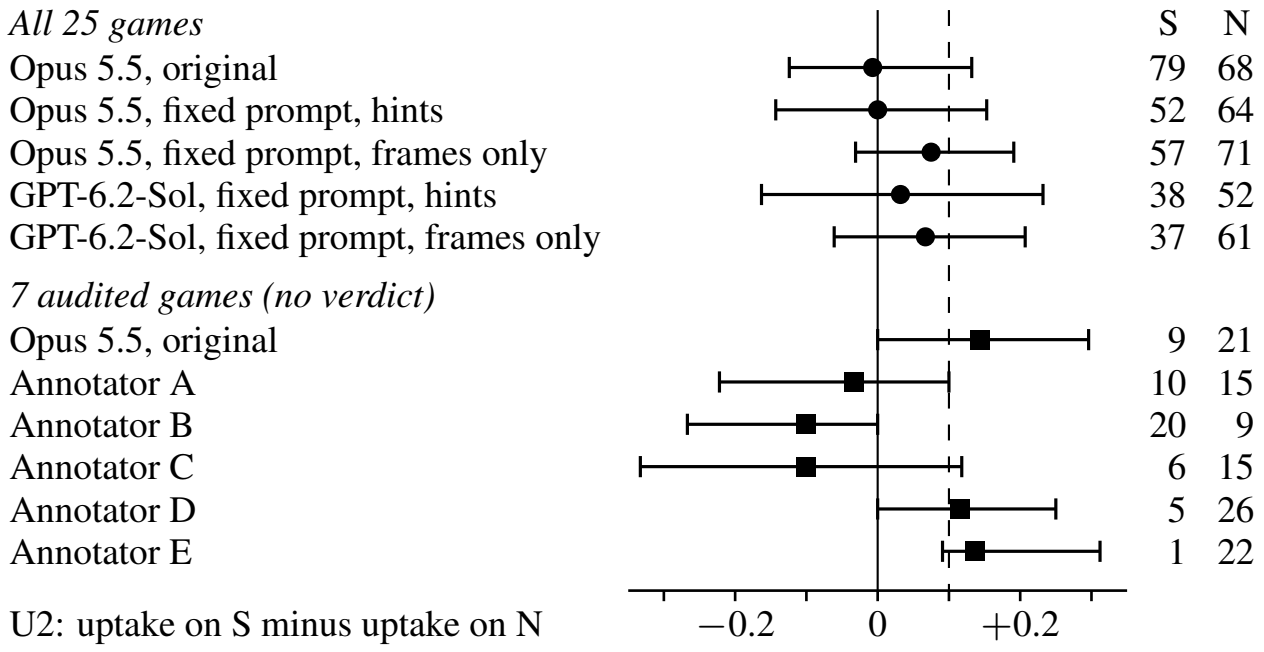
\begin{figure}[t]
  \centering
  \def\UtwoLeft{4.10}%
  \def\UtwoScale{4.714}%
  \def\UtwoX#1{\UtwoLeft+(#1+0.35)*\UtwoScale}%
  \def\UtwoColS{7.80}%
  \def\UtwoColN{8.25}%
  \def\UtwoRow#1#2#3#4#5#6#7#8{%
    \node[anchor=base west] at (0,#1-0.083) {#2};
    \draw[line width=0.6pt] ({\UtwoX{#4}},#1) -- ({\UtwoX{#5}},#1);
    \draw[line width=0.6pt] ({\UtwoX{#4}},#1-0.07) -- ({\UtwoX{#4}},#1+0.07);
    \draw[line width=0.6pt] ({\UtwoX{#5}},#1-0.07) -- ({\UtwoX{#5}},#1+0.07);
    \node[#6, fill=black, minimum size=3.6pt] at ({\UtwoX{#3}},#1) {};
    \node[anchor=base east] at (\UtwoColS,#1-0.083) {#7};
    \node[anchor=base east] at (\UtwoColN,#1-0.083) {#8};
  }%
  \begin{tikzpicture}[x=1cm, y=1cm, font=\scriptsize, every node/.style={inner sep=0pt}]
    \draw[line width=0.4pt] ({\UtwoX{0}},0.08) -- ({\UtwoX{0}},-3.76);
    \draw[line width=0.4pt, dashed] ({\UtwoX{0.10}},0.08) -- ({\UtwoX{0.10}},-3.76);
    \node[anchor=base west] at (0,-0.083) {\emph{All 25 games}};
    \node[anchor=base] at (\UtwoColS-0.123,-0.083) {S};
    \node[anchor=base] at (\UtwoColN-0.123,-0.083) {N};
    \UtwoRow{-0.30}{Opus 5.5, original}{-0.007}{-0.124}{0.132}{circle}{79}{68}
    \UtwoRow{-0.58}{Opus 5.5, fixed prompt, hints}{0.000}{-0.143}{0.153}{circle}{52}{64}
    \UtwoRow{-0.86}{Opus 5.5, fixed prompt, frames only}{0.075}{-0.031}{0.191}{circle}{57}{71}
    \UtwoRow{-1.14}{GPT-6.2-Sol, fixed prompt, hints}{0.032}{-0.163}{0.232}{circle}{38}{52}
    \UtwoRow{-1.42}{GPT-6.2-Sol, fixed prompt, frames only}{0.067}{-0.061}{0.207}{circle}{37}{61}
    \node[anchor=base west] at (0,-1.883) {\emph{7 audited games (no verdict)}};
    \UtwoRow{-2.10}{Opus 5.5, original}{0.143}{0.000}{0.296}{rectangle}{9}{21}
    \UtwoRow{-2.38}{Annotator A}{-0.033}{-0.222}{0.100}{rectangle}{10}{15}
    \UtwoRow{-2.66}{Annotator B}{-0.100}{-0.267}{0.000}{rectangle}{20}{9}
    \UtwoRow{-2.94}{Annotator C}{-0.100}{-0.333}{0.118}{rectangle}{6}{15}
    \UtwoRow{-3.22}{Annotator D}{0.115}{0.000}{0.250}{rectangle}{5}{26}
    \UtwoRow{-3.50}{Annotator E}{0.136}{0.091}{0.312}{rectangle}{1}{22}
    \draw[line width=0.5pt] ({\UtwoX{-0.35}},-3.76) -- ({\UtwoX{0.35}},-3.76);
    \foreach \TickAt in {-0.30,-0.20,-0.10,0,0.10,0.20,0.30}
      \draw[line width=0.5pt] ({\UtwoX{\TickAt}},-3.76) -- ({\UtwoX{\TickAt}},-3.83);
    \foreach \TickAt/\TickText in {-0.20/{\mns0.2},0/{0},0.20/{\pls0.2}}
      \node[anchor=base] at ({\UtwoX{\TickAt}},-4.06) {\TickText};
    \node[anchor=base west] at (0,-4.06) {U2: uptake on S minus uptake on N};
  \end{tikzpicture}
  \caption{U2 with 90\% game-bootstrap intervals under each label source, and the S and N opportunity levels that enter the comparison.
  Only the first row carries a registered verdict (inconclusive); the others were added afterwards, seven games are below the registered floor of eight, and E's S side is a single level-run.
  ``No meaningful selectivity'' needs the upper end below the dashed line at \pls0.10.}
  \label{fig:forest}
\end{figure}

\noindent\textbf{Precision.}
U2's interval corresponds to a standard error of about 0.078, so the design detects selectivity with 80\% probability only if the true \SmN{} difference is about 19 points or more (a post hoc calculation; \cref{app:noise}).

\noindent\textbf{Which levels are compared.}
U2 compares S with N opportunity levels and leaves V levels out, so the label source sets its sample (\cref{fig:forest}).
With the original labels 147 of the 179 opportunity levels enter the comparison; with the four fixed-prompt label sets, between 90 and 128.
Over the 25 games U2 runs from \mns0.007 to \pls0.075, a spread of about one standard error, and every interval contains both 0 and \pls0.10: no label set shows selectivity, and none rules it out.
On the seven audited games it is \pls0.143 [0.000, \pls0.296] with the model's labels and runs from \mns0.100 to \pls0.136 with the annotators': negative for three of them, positive for two.
The number of S opportunity levels ranges from 1 to 20 (\cref{tab:u2-source} in \cref{app:labels}). E's estimate rests on one.

\section{Lessons and open questions}
\label{sec:checks}

Three lessons follow from this case.

\begin{enumerate}[leftmargin=*, itemsep=2pt, topsep=3pt]
  \item \textbf{Audit model-written split labels with several auditors who have not seen them.}
  Report \kap{}, with intervals, among the auditors as well as between each auditor and the model.
  Against two annotators our model's count of new levels lay outside the human range; against five it lies inside, above four of them.
  Give the auditors the model's inputs, or rerun the model on theirs.
  Keep and read the annotating model's session record: ours shows that the definitions were written after the labels and that counts scanned from the game files were in context.

  \item \textbf{Report the statistic under each label source, with the number of items compared.}
  A category that a contrast leaves out lets the annotator choose its sample.
  Here the compared level-runs ranged from 90 to 147 of 179.

  \item \textbf{Freeze decision rules and report the smallest detectable difference.}
  A difference between two subsets is far less precise than a rate over all items.
  Here the design could detect about 19 points, so its null result is not evidence of no difference.
\end{enumerate}

\noindent Three questions remain open.

\begin{enumerate}[leftmargin=*, itemsep=2pt, topsep=3pt]
  \item \textbf{Who should say what is new?}
  Labels from first frames are perceptual: what a frame shows to a model or a person.
  A simulated benchmark offers two other readings, a structural one (what the game files define for the first time) and an experiential one (what the agent has met in play).
  Our original labels mix the first two, since their session had game-file counts in context.
  Which reading should a benchmark ship?

  \item \textbf{What should happen to the middle?}
  Binary labels with abstention, graded novelty, or tags per element would each remove the category that the contrast leaves out.
  \Cref{app:examples} illustrates a proposed rule for the S/V and V/N boundaries. Would it improve agreement in a new blind audit?

  \item \textbf{How should such results be reported?}
  A conditional result could be given as a range over label sources, as results are over seeds. How many sources are enough?
\end{enumerate}

\section{Limitations and conclusion}
\label{sec:conclusion}

\noindent\textbf{Limitations.}
One model wrote the analysed labels, in a session that had the first frames, automatic hints, and counts and excerpts from the game files; the human annotators had the frames and the definitions, under two displays.
The five human annotators are authors, and the audit covers 44 levels in 7 games.
The measurement is observational: it shows where the agent calls its kept functions, not whether doing so saves actions, and a registered keep-versus-clear ablation did not run (\cref{app:prereg}).
It covers one model in one harness.
Uptake is binary and near its ceiling.
The pre-registered U2 compares pooled uptake rates. After post hoc stratification by level position and the number of functions available at entry, the direction of the gap remains uncertain (\cref{app:strata}).

\noindent\textbf{Conclusion.}
Tool reuse was measurable without novelty labels, with similar results in the parent configuration.
Whether the agent reuses tools more on familiar levels remains unclear. The \SmN{} estimate is imprecise under every model label set, and disagreement over V changes which levels enter the comparison.
More runs could improve precision, but defining the comparison still requires asking ``familiar to whom?''
Next steps include the now feasible registered ablation to test whether reuse helps (\cref{app:prereg}) and a structural definition of novelty based on game files.

\clearpage
\appendix
\crefalias{section}{appendix}%
\newcommand{\gameid}[1]{\texttt{#1}}
\section{Annotation and audit details}
\label{app:labels}

\noindent\textbf{Rendering.}
Each of the 25 public games was loaded with the official engine from the competition data (arcengine 0.9.3), the way the official toolkit loads it.
For level $i$ the script jumps to the level, issues a level reset and keeps the last returned frame as the level's first frame.
No level was played, and all 183 levels rendered.

\noindent\textbf{Post hoc rendering check.}
The images used to label SC25 levels 4--6 retained a selection from level~3.
We replayed the recorded actions from two runs of the measured configuration and four of the parent configuration.
Across the 11 first visits to these three levels, each opening grid differed from the corresponding image in 27 of 4,096 cells.
Clearing the selection before rendering reproduced all 11 observed grids.
We did not relabel the corrected images.

We checked how much these levels affected U2 in the measured configuration.
With the original labels, the estimated \SmN{} difference was $-0.73$ percentage points.
Excluding SC25 levels 4--6 gave $-0.35$ points (90\% game-bootstrap interval $[-12.17,+13.81]$).
Excluding the entire game gave $-0.50$ points $[-12.75,+14.22]$.
In the latter analysis, 83 to 140 of the remaining 170 opportunity levels entered U2 across the five model label sets.
All five intervals included both 0 and $+10$ percentage points.

\noindent\textbf{Labelling.}
The annotator was one session of a multimodal model, Claude Opus~5.5, in the Claude Code client; the session record shows this model for every reply.
It read, as images, the 25 strips that show the first frames of all levels of a game side by side, each frame captioned with its level number and human baseline (\cref{fig:frames} shows the frames of one strip).
It also had automatically extracted features of every level: the colours that earlier levels of the game lack and the numbers of new small-object types and shapes.
It remarked that the shape features were noisy and that the new colours were comparatively clean.
The session had seen more than the frames: shortly before, it had scanned the game files and printed, for each level, the number of sprite definitions that no earlier level uses, and it had read excerpts of three games' level definitions.
It labelled every level from level~2 on against the earlier levels of the same game, with a one-line note per level.
No written definition preceded the labels: the three categories are the model's own, and it wrote the definitions of \cref{sec:labels} right after the labels.
The human annotators and the later model runs worked from these definitions.

\noindent\textbf{Label file.}
The definitions were first written in another language; \cref{sec:labels} gives them in English.
The label file was hashed and frozen on 2026-10-25, with the first version of the analysis plan (\cref{app:prereg}).
\Cref{tab:pergame-labels} lists the labels per game.
Averaged over the 25 games, level~1 carries 3.5\% of a game's score weight, S levels 42.0\% and N levels 38.9\%; half of the last two levels of a game are S.
The human action baselines show no association with the labels after controlling for game and position, so they cannot serve as an outside check of the labels.

\begin{table}[t]
  \centering
  \footnotesize
  \setlength{\tabcolsep}{5pt}
  \begin{tabular}{@{}lrll@{}}
    \toprule
    Game & Levels & Labels from level 2 on & S/V/N \\
    \midrule
    \gameid{ar25} & 8  & S V S V S S S     & 5/2/0 \\
    \gameid{bp35} & 9  & N N S N S S N S   & 4/0/4 \\
    \gameid{cd82} & 6  & V N S S S         & 3/1/1 \\
    \gameid{cn04} & 6  & V N S S S         & 3/1/1 \\
    \gameid{dc22} & 6  & V N N N N         & 0/1/4 \\
    \gameid{ft09} & 6  & N S V N N         & 1/1/3 \\
    \gameid{g50t} & 7  & S N N S N S       & 3/0/3 \\
    \gameid{ka59} & 7  & V N S N S S       & 3/1/2 \\
    \gameid{lf52} & 10 & N S N S N S N S V & 4/1/4 \\
    \gameid{lp85} & 8  & V V S S S S S     & 5/2/0 \\
    \gameid{ls20} & 7  & N N S N S N       & 2/0/4 \\
    \gameid{m0r0} & 6  & N N S N V         & 1/1/3 \\
    \gameid{r11l} & 6  & N V N V S         & 1/2/2 \\
    \gameid{re86} & 8  & N S N S N S N     & 3/0/4 \\
    \gameid{s5i5} & 8  & N V S N N V N     & 1/2/4 \\
    \gameid{sb26} & 8  & N S N S S S V     & 4/1/2 \\
    \gameid{sc25} & 6  & N N V N S         & 1/1/3 \\
    \gameid{sk48} & 8  & S V N N N S S     & 3/1/3 \\
    \gameid{sp80} & 6  & N S N N V         & 1/1/3 \\
    \gameid{su15} & 9  & N V N S N S N V   & 2/2/4 \\
    \gameid{tn36} & 7  & N N V N N N       & 0/1/5 \\
    \gameid{tr87} & 6  & N S S N S         & 3/0/2 \\
    \gameid{tu93} & 9  & N S N S S N S S   & 5/0/3 \\
    \gameid{vc33} & 7  & S V N S V S       & 3/2/1 \\
    \gameid{wa30} & 9  & N N N S N V V S   & 2/2/4 \\
    \midrule
    All  & 183 & 158 labelled     & 63/26/69 \\
    \bottomrule
  \end{tabular}
  \caption{The model's labels per public game, from level~2 on.}
  \label{tab:pergame-labels}
\end{table}

\noindent\textbf{Audit protocol.}
The sample is the 44 levels fixed in the pre-registration: every level from level~2 on in seven games drawn whole with seed 20261026 (lf52, bp35, ls20, sc25, g50t, m0r0, sp80).
Five of the authors, A to E, labelled it, each on their own, in an offline page with the first frames and the definitions, without the model's labels or its hints.
A and B labelled first, on frames in their original colours captioned with the human baselines; C, D and E labelled two weeks later on a page redesigned for visual comfort, with the definitions in English, muted colours and no baselines.
A and B did not relabel, since they had already seen these levels.
For both groups the rules were recorded before any of their labels existed; for the second they include the quantities that need more than two annotators: the majority label, Fleiss' \kap{}, the summary of the pairwise \kap{} and the number of unanimous levels.
All five reported no exposure to AI labels, label statistics or drafts.
A's file was on B's computer before B labelled; B reports not having opened it.
One example in the definitions, fog, describes an audited level (level~7 of the game in \cref{fig:frames}); three annotators labelled it N and two V.
Labelling took 16.5, 5.7, 10.1, 8.3 and 20.2 minutes for A to E, about an hour in all.
All five annotators are reported, with no adjudication and no label changed, and every registered result in this paper uses the model's frozen labels.

\noindent\textbf{Agreement.}
\Cref{tab:confusion} gives each annotator's confusion table against the model, \cref{tab:pairs} the agreement of all fifteen pairs, and \cref{tab:u2-source} the label counts and U2 under each label source.
\kap{} is unweighted Cohen's kappa with a 90\% game-bootstrap interval (2,000 resamples).
Over the ten pairs of annotators, \kap{} has a minimum of 0.150, a median of 0.355 and a maximum of 0.523.
The four pairs within a group (A with B; C, D and E with one another) have \kap{} 0.333 to 0.523, and the six pairs across the two groups 0.150 to 0.403; with two and three annotators, the display and the people cannot be told apart.
The model's \kap{} is above the within-group median (0.423) for the same four annotators.
Fleiss' \kap{} is 0.332 [0.223, 0.408] over the five annotators and 0.447 [0.295, 0.568] over C, D and E.
All five chose the same label on 12 of the 44 levels, 6 S and 6 N, and the model has that label on all 12.
A majority label, one chosen by at least three of the five, exists for 35 levels (16 S, 3 V and 16 N); the other 9 levels have none, so U2 was not recomputed with it.
On the 35 levels the model agrees with the majority label on 28: raw agreement 0.800, \kap{} 0.639 [0.497, 0.735].
The majority label is S/V/N 13/1/1 on the model's S levels, 1/0/0 on its V level and 2/2/15 on its N levels.

\begin{table}[t]
  \centering
  \footnotesize
  \setlength{\tabcolsep}{3.1pt}
  \begin{tabular}{@{}l rrr @{\hspace{11pt}} rrr @{\hspace{11pt}} rrr @{\hspace{11pt}} rrr @{\hspace{11pt}} rrr@{}}
    \toprule
       & \multicolumn{3}{c}{A} & \multicolumn{3}{c}{B} & \multicolumn{3}{c}{C} & \multicolumn{3}{c}{D} & \multicolumn{3}{c}{E} \\
    \cmidrule(lr){2-4}\cmidrule(lr){5-7}\cmidrule(lr){8-10}\cmidrule(lr){11-13}\cmidrule(lr){14-16}
    AI & S & V & N & S & V & N & S & V & N & S & V & N & S & V & N \\
    \midrule
    S & 16 & 0 & 0  & 13 & 2 & 1  & 10 & 5 & 1  & 13 & 1 & 2  & 8 & 6 & 2 \\
    V & 2  & 1 & 1  & 4  & 0 & 0  & 2  & 2 & 0  & 1  & 1 & 2  & 0 & 3 & 1 \\
    N & 2  & 9 & 13 & 9  & 4 & 11 & 2  & 6 & 16 & 0  & 2 & 22 & 2 & 4 & 18 \\
    \bottomrule
  \end{tabular}
  \caption{Confusion tables of the human audit (44 levels): rows are the model's labels (AI), columns each annotator's.}
  \label{tab:confusion}
\end{table}

\begin{table}[t]
  \centering
  \footnotesize
  \setlength{\tabcolsep}{5pt}
  \begin{tabular}{@{}lcccc@{}}
    \toprule
    Pair & Raw agr. & \kap{} & 90\% interval & S vs N \\
    \midrule
    AI and A & 0.682 & 0.503 & [0.308, 0.681] & 29/31 \\
    AI and B & 0.545 & 0.272 & [0.124, 0.416] & 24/34 \\
    AI and C & 0.636 & 0.438 & [0.238, 0.603] & 26/29 \\
    AI and D & 0.818 & 0.672 & [0.486, 0.865] & 35/37 \\
    AI and E & 0.659 & 0.459 & [0.292, 0.618] & 26/30 \\
    \midrule
    A and B & 0.591 & 0.333 & [0.186, 0.460] & 25/29 \\
    A and C & 0.591 & 0.385 & [0.238, 0.536] & 22/25 \\
    A and D & 0.614 & 0.403 & [0.251, 0.546] & 26/31 \\
    A and E & 0.500 & 0.262 & [0.067, 0.421] & 20/23 \\
    B and C & 0.545 & 0.318 & [0.170, 0.424] & 22/27 \\
    B and D & 0.500 & 0.217 & [0.082, 0.324] & 22/34 \\
    B and E & 0.409 & 0.150 & [0.002, 0.294] & 18/25 \\
    C and D & 0.659 & 0.470 & [0.322, 0.590] & 27/29 \\
    C and E & 0.591 & 0.376 & [0.120, 0.576] & 21/23 \\
    D and E & 0.705 & 0.523 & [0.393, 0.647] & 28/30 \\
    \bottomrule
  \end{tabular}
  \caption{Agreement of every pair among the model (AI) and the five annotators on the 44 audited levels, with the agreement columns of \cref{tab:audit}.}
  \label{tab:pairs}
\end{table}

\begin{table}[t]
  \centering
  \footnotesize
  \setlength{\tabcolsep}{3pt}
  \begin{tabular}{@{}llccrl@{}}
    \toprule
    Labels & S/V/N & Opp. & Uptake & U2 & 90\% interval \\
    \midrule
    AI & 16/4/24  & 9, 21  & 1.000, 0.857 & \pls0.143 & [0.000, \pls0.296] \\
    A  & 20/10/14 & 10, 15 & 0.900, 0.933 & \mns0.033 & [\mns0.222, \pls0.100] \\
    B  & 26/6/12  & 20, 9  & 0.900, 1.000 & \mns0.100 & [\mns0.267, 0.000] \\
    C  & 14/13/17 & 6, 15  & 0.833, 0.933 & \mns0.100 & [\mns0.333, \pls0.118] \\
    D  & 14/4/26  & 5, 26  & 1.000, 0.885 & \pls0.115 & [0.000, \pls0.250] \\
    E  & 10/13/21 & 1, 22  & 1.000, 0.864 & \pls0.136 & [\pls0.091, \pls0.312] \\
    \bottomrule
  \end{tabular}
  \caption{Label counts on the 44 audited levels, and opportunity levels (S, N), uptake (S, N) and U2 on the seven audited games under each label source.
  Seven games are below the eight-game floor, so no verdict is given.
  Resamples of games that leave S or N without an opportunity level are skipped, so with E's labels, where the S side is a single level, the interval is conditional on the game that holds it.}
  \label{tab:u2-source}
\end{table}

\noindent\textbf{A second model.}
We also asked a second multimodal model, GPT-6.2-Sol (reasoning effort ``high''), for the same labels.
For each game it received, in a fresh session without tools, the image with the captioned frames that the first model saw, the game's automatically extracted features with their colour palette, and the definitions of \cref{sec:labels}, as one fixed prompt.
The prompt and the quantities below were fixed before any of its labels existed; the run was made once, and no label was changed.
The first model had worked differently: it had no written definitions, saw all games in one session, and had the scan of the game files in its context.
The two label sets therefore differ in procedure as well as in model.

The second model spreads its labels differently: its S/V/N counts are 29/75/54 over the 158 levels, against 63/26/69 for the first model.
Raw agreement and \kap{} between the two models are 0.608 and 0.439 [0.343, 0.535] (\cref{tab:model2}).
Nearly all of the disagreement is about V: the second model moved 37 of the first model's 63 S labels and 18 of its 69 N labels to V, and where both chose S or N they agree on 76 of 77 levels.
On the 44 audited levels its counts are 9/17/18, and raw agreement and \kap{} are 0.636 and 0.455 [0.369, 0.543] with the first model, 0.523 and 0.307 [0.102, 0.442] with A, and 0.455 and 0.237 [0.082, 0.403] with B; with C, D and E, \kap{} is 0.211, 0.344 and 0.435.
It agrees less with each of the five annotators than the first model does, and less with their majority label (\cref{tab:models-humans}): raw agreement 0.600 and \kap{} 0.403 [0.289, 0.492] on the 35 levels that have one, against 0.800 and 0.639 for the first model.
Its N labels follow new colours even more closely than the first model's (51 of 69, 74\%): 44 (81\%) of its 54 N labels are on levels with a colour that earlier levels of the game lack, against 17 (23\%) of its 75 V labels and 4 (14\%) of its 29 S labels.

With the second model's labels, U2 over all 25 games is \pls0.032 [\mns0.163, \pls0.232], from 38 S and 52 N opportunity levels (uptake 0.763 and 0.731); the interval again contains both 0 and \pls0.10.
On the seven audited games it is \pls0.111 [0.000, \pls0.211], from 7 S and 18 N opportunity levels: the same sign as with the first model's labels and with D's and E's, and the opposite of A's, B's and C's.

\begin{table}[t]
  \centering
  \footnotesize
  \setlength{\tabcolsep}{7pt}
  \begin{tabular}{@{}lrrr@{}}
    \toprule
                & \multicolumn{3}{c}{Second model} \\
    First model & S & V & N \\
    \midrule
    S & 26 & 37 & 0 \\
    V & 2  & 20 & 4 \\
    N & 1  & 18 & 50 \\
    \bottomrule
  \end{tabular}
  \caption{Labels of the two models on the 158 levels.
  Rows are the first model, whose labels are the frozen ones; columns are the second model.}
  \label{tab:model2}
\end{table}

\noindent\textbf{Labels and new colours.}
Of the first model's 69 N labels, 51 (74\%) are on levels with a colour that earlier levels of the game lack; of its 26 V labels, 9 (35\%); of its 63 S labels, 5 (8\%).
Under the definitions a new colour by itself does not make a level N; they list colour changes among the examples of both S and V.
\Cref{tab:colour} asks the same of every label source.
Eighteen of the 44 audited levels have such a colour.
The first model labelled all 18 of them N, and the second model 15.
A did so for 11 and put the other 7 at V; B did so for 8, with 4 at V and 6 at S; C did so for 11, D for 17 and E for 15.
On the 26 audited levels without a new colour the seven sources gave N to 6, 3, 3, 4, 6, 9 and 6 levels.
The annotators thus split on what a new colour means: D and E read it as a new element type about as often as the models do, and A, B and C on 8 to 11 of the 18 levels.
The first model's surplus of N labels over A and B is mostly on new-colour levels: 7 of the 10 it has more than A, and 10 of the 12 it has more than B.
Over all 158 levels the two models labelled 51 and 44 of the 65 new-colour levels N, and 18 and 10 of the other 93.
The first model could see these colours in the frames and had them listed as hints, and its session remarked that new colours were its cleanest hint.
Both models had the colours listed and the humans did not; the runs without hints below take that difference away.
The comparison was specified before the human labels were split by colour.

\begin{table}[t]
  \centering
  \footnotesize
  \setlength{\tabcolsep}{5pt}
  \begin{tabular}{@{}lcc@{}}
    \toprule
    Labels & New-colour levels & Other levels \\
    \midrule
    \multicolumn{3}{@{}l}{\emph{44 audited levels (18 with a new colour, 26 without)}} \\
    First model  & 0/0/18 & 16/4/6 \\
    Second model & 0/3/15 & 9/14/3 \\
    A            & 0/7/11 & 20/3/3 \\
    B            & 6/4/8  & 20/2/4 \\
    C            & 2/5/11 & 12/8/6 \\
    D            & 0/1/17 & 14/3/9 \\
    E            & 1/2/15 & 9/11/6 \\
    \midrule
    \multicolumn{3}{@{}l}{\emph{All 158 levels (65 with a new colour, 93 without)}} \\
    First model  & 5/9/51  & 58/17/18 \\
    Second model & 4/17/44 & 25/58/10 \\
    \bottomrule
  \end{tabular}
  \caption{S/V/N labels of each source on levels that show a colour earlier levels of the game lack, and on the other levels.}
  \label{tab:colour}
\end{table}

\noindent\textbf{Removing the hints.}
To tell the hints apart from the models' own reading of the frames, we ran both models again without them.
The \emph{frames-only} prompt is the second model's prompt without the feature record and the palette: the captioned frames and the definitions.
GPT-6.2-Sol ran once more with it, exactly as before.
Claude Opus~5.5 ran under both prompts, because its original labels came from a different procedure; each game and condition went to a fresh sub-agent of a Claude Code session that was given the prompt and the image.
These sub-agents could have opened other files, and their session records show that none did.
The design and the prompts were fixed before the runs, and each run was made once.

\Cref{tab:ablation} gives the result.
The hints did not change how often the models call a new-colour level N: with them and without them, Claude Opus~5.5 labelled 17 of the 18 audited new-colour levels N and GPT-6.2-Sol 15, against 8 to 17 for the five annotators.
Over all 65 new-colour levels the counts are 50 and 50 for Claude Opus~5.5, and 44 and 44 for GPT-6.2-Sol, although 5 and 10 of these levels change label between the two runs.
New colours remained associated with N labels, though other visible changes could explain the association (\cref{app:examples}).

Within a model the two prompts give close labels: over the 158 levels, raw agreement and \kap{} are 0.867 and 0.795 [0.740, 0.843] for Claude Opus~5.5, and 0.829 and 0.726 [0.656, 0.792] for GPT-6.2-Sol.
The procedure matters more than the hints.
The first model's original labels agree with its own fixed-prompt labels at 0.747 and 0.616 [0.515, 0.707] with hints, and at 0.741 and 0.600 [0.515, 0.679] without; under the fixed prompt it uses V for 50 and 44 levels where its original session used V for 26.
Under one procedure the two models agree at 0.766 and 0.644 [0.565, 0.716] with hints and at 0.709 and 0.558 [0.492, 0.625] without, both above the 0.439 between the original labels and GPT-6.2-Sol.
Over the ten pairs of the five model label sets, 408 of the 425 disagreements involve V, and where both sets of a pair chose S or N they agree on 96.1\% to 100\% of the levels (823 of 840 in all).
Removing the hints does not bring the models closer to the annotators in any consistent way (\cref{tab:models-humans}): without them, \kap{} rises for two annotators and falls for three with Claude Opus~5.5, and rises for one and falls for four with GPT-6.2-Sol.
The first model's original labels are closer to the majority label (\kap{} 0.639) than any of the four fixed-prompt label sets (0.308 to 0.499), and closer to four of the five annotators.

U2 over the 25 games lies between \mns0.007 and \pls0.075 under the five model label sets, and every interval contains both 0 and \pls0.10.
The rates move as well: across the five sets uptake runs from 0.750 to 0.838 on S and from 0.731 to 0.779 on N.
On the seven audited games all five give a positive U2, \pls0.105 to \pls0.167; the five annotators' labels give \mns0.100 to \pls0.136.
The Claude and GPT runs differ in client, in how the image is supplied and in available tools, so comparisons between the two models mix in the client; comparisons within a model do not.
Everything above about the second model, the new colours and the runs without hints was added after the registered analyses and carries no verdict.

\begin{table*}[t]
  \centering
  \footnotesize
  \setlength{\tabcolsep}{4pt}
  \begin{tabular}{@{}lccccccll@{}}
    \toprule
              & \multicolumn{2}{c}{S/V/N} & \multicolumn{2}{c}{N on new-colour levels} & \multicolumn{2}{c}{N on other levels} & \multicolumn{2}{c}{25 games} \\
    Label set & 158 & 44 & of 18 & of 65 & of 26 & of 93 & Opp. & U2 \\
    \midrule
    Opus~5.5, original session & 63/26/69 & 16/4/24 & 18 & 51 & 6 & 18 & 79, 68 & \mns0.007 [\mns0.124, \pls0.132] \\
    Opus~5.5, fixed prompt, hints & 41/50/67 & 10/12/22 & 17 & 50 & 5 & 17 & 52, 64 & 0.000 [\mns0.143, \pls0.153] \\
    Opus~5.5, fixed prompt, frames only & 42/44/72 & 7/13/24 & 17 & 50 & 7 & 22 & 57, 71 & \pls0.075 [\mns0.031, \pls0.191] \\
    GPT-6.2-Sol, fixed prompt, hints & 29/75/54 & 9/17/18 & 15 & 44 & 3 & 10 & 38, 52 & \pls0.032 [\mns0.163, \pls0.232] \\
    GPT-6.2-Sol, fixed prompt, frames only & 27/73/58 & 6/19/19 & 15 & 44 & 4 & 14 & 37, 61 & \pls0.067 [\mns0.061, \pls0.207] \\
    \midrule
    Annotator A & -- & 20/10/14 & 11 & -- & 3 & -- & -- & -- \\
    Annotator B & -- & 26/6/12 & 8 & -- & 4 & -- & -- & -- \\
    Annotator C & -- & 14/13/17 & 11 & -- & 6 & -- & -- & -- \\
    Annotator D & -- & 14/4/26 & 17 & -- & 9 & -- & -- & -- \\
    Annotator E & -- & 10/13/21 & 15 & -- & 6 & -- & -- & -- \\
    \bottomrule
  \end{tabular}
  \caption{Ten label sets: the first model's original labels (the frozen ones, used for every registered result), the two models under one fixed prompt with and without the automatic hints, and the five human annotators.
  S/V/N counts are over all 158 levels and over the 44 audited ones; N counts are split by whether a level shows a colour that earlier levels of its game lack (18 of the 44 audited levels and 65 of all 158 do).
  Opp.: the S and N opportunity levels that enter the comparison, of 179.
  U2 is uptake on S levels minus uptake on N levels with a 90\% game-bootstrap interval; only the first row carries a registered verdict (inconclusive).}
  \label{tab:ablation}
\end{table*}

\begin{table}[t]
  \centering
  \footnotesize
  \setlength{\tabcolsep}{3.6pt}
  \begin{tabular}{@{}lcccccc@{}}
    \toprule
    Label set & A & B & C & D & E & Maj. \\
    \midrule
    Opus, original    & 0.503 & 0.272 & 0.438 & 0.672 & 0.459 & 0.639 \\
    Opus, hints       & 0.260 & 0.179 & 0.374 & 0.476 & 0.458 & 0.491 \\
    Opus, frames only & 0.206 & 0.176 & 0.372 & 0.508 & 0.557 & 0.499 \\
    GPT, hints        & 0.307 & 0.237 & 0.211 & 0.344 & 0.435 & 0.403 \\
    GPT, frames only  & 0.224 & 0.174 & 0.245 & 0.279 & 0.428 & 0.308 \\
    \bottomrule
  \end{tabular}
  \caption{Cohen's \kap{} of each model label set with each annotator on the 44 audited levels and, in the last column, with the majority label on the 35 levels that have one.
  The rows are the five model label sets of \cref{tab:ablation}: Claude Opus~5.5 in its original session and under the fixed prompt, and GPT-6.2-Sol under the fixed prompt.}
  \label{tab:models-humans}
\end{table}

\section{Pre-registration timeline}
\label{app:prereg}

\Cref{tab:timeline} lists the registration, its amendments and the analyses in order.
We kept the pre-registration locally and did not deposit it in a public registry. We recorded file hashes at each step before collecting or opening the data it governed.

\begin{table}[t]
  \centering
  \footnotesize
  \setlength{\tabcolsep}{4pt}
  \begin{tabular}{@{}p{1.55cm}p{6.3cm}@{}}
    \toprule
    Date (UTC) & Event \\
    \midrule
    2026-10-25 & First freeze: the labels and the analysis plan. The question was causal: does keeping the agent's functions across levels, against clearing them at each new level, save actions on S levels without costing actions on N levels? \\
    2026-10-25 & Amendments 1 and 2: the ablation model was changed, and a manipulation-check gate was added for the ablation (at least 3 functions retained, a retained function reused on a later level, and at least 2 levels completed, on four games). \\
    2026-10-26 & Amendment 3: the primary question became the observational one of this paper (U1 and U2), with the thresholds and data floors of \cref{sec:measure}. Two pilot runs of the measured model on one game had shown almost no calls to kept functions on later levels. No confirmatory data existed; the pilots are excluded from all statistics, and the ablation became optional. \\
    2026-10-27 & Amendments 4 and 5: the data plan. The measured configuration was pinned; every run that had already been inspected was listed and excluded as a whole run; the sensitivity analyses T1 and T2 and their code were added; the validity rule for game-runs was fixed; the audit sample of 44 levels and its agreement statistic were fixed. \\
    2026-10-27 & The parent-configuration analysis ran once. \\
    2026-10-30 & Deadline of the ablation gate. No candidate model had passed, so the ablation did not run and we make no causal claim. \\
    2026-11-01 & The frozen analysis of the measurement run ran once. A separate rerun from the sealed files gave byte-identical outputs. \\
    2026-11-05 & The rules of the human audit were recorded. \\
    2026-11-07 & Both human label files were hashed; the comparison followed. \\
    2026-11-20 & The rules for three further annotators were recorded. \\
    2026-11-21 & Their label files were hashed; the comparison followed. \\
    2026-11-21 & The second model's labelling, the new-colour comparison and the runs without hints were each specified and then run once (\movedref). \\
    \bottomrule
  \end{tabular}
  \caption{Registration, amendments and analyses.}
  \label{tab:timeline}
\end{table}

\noindent\textbf{The ablation gate.}
A keep-versus-clear ablation was to run only on a model that passes the three gate conditions on four games.
No model passed by the deadline.
One candidate (Gemma~4) was excluded after a smoke run with 0 function definitions in 446 Python calls and 0 levels.
For a second candidate (Muse Glimmer-30B), the smoke runs at both reasoning settings are undetermined: 5 of the 8 game-runs were cut by the wall clock, and the other 3 fell into loops that repeated the same text verbatim.
The measured model's own gate counts became available only with the measurement run, after the deadline: on the four gate games it had 199 kept functions, 17 functions with a carried call and 34 completed levels, so it meets all three conditions.
The ablation is therefore feasible with this model, and it is the natural next step.

\noindent\textbf{Measurement run.}
The measured agent is pinned to one notebook version and played all 25 public games in 2 passes, with a per-game wall clock of 14,509~s.
All 50 game-runs are valid under the registered rule, and the run took 4.15 GPU-hours.
A safety stop at 290 minutes, registered before the run, did not trigger.

\section{Units, parser and per-game counts}
\label{app:parser}

\begin{figure*}[t]
  \centering
  \includegraphics[width=\textwidth]{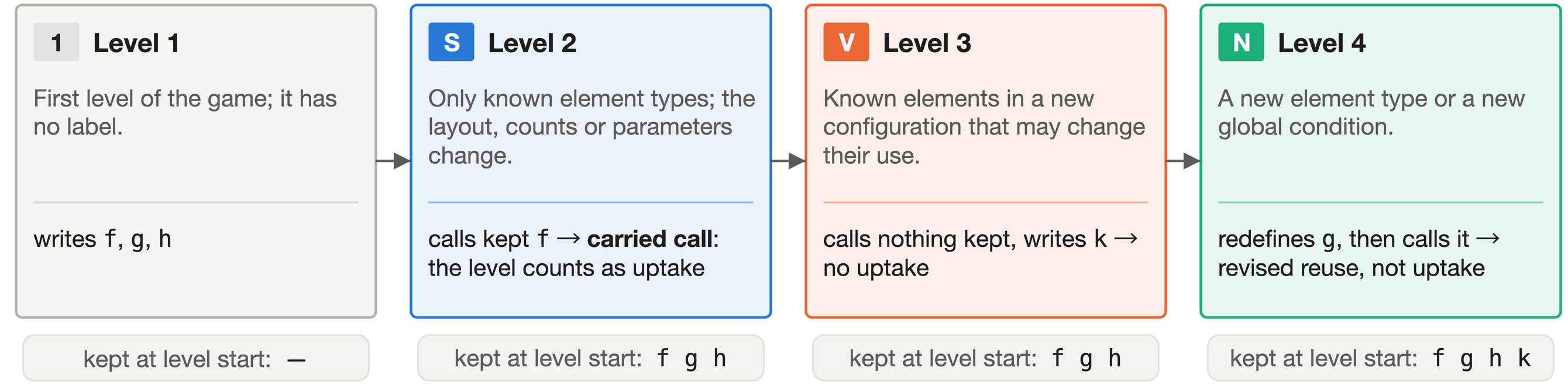}
  \caption{Units of the measurement (an illustration; function names are placeholders).
  A level counts as uptake when the agent calls a function it kept from earlier levels without first redefining it.
  A redefinition counts as revised reuse.}
  \label{fig:units}
\end{figure*}

\noindent\textbf{Terms.}
A \emph{game-run} is one game played once; a \emph{pass} plays each public game once.
A function is \emph{kept} when the harness lists it as retained, and \emph{kept at the start of a level} when it is listed before the level's first snippet.
A kept function is \emph{eligible} if it was defined before the last level the run reached.
A \emph{carried call} calls a function kept at the start of the level that the level has not redefined.
A \emph{level-run} is one level in one game-run.
An \emph{opportunity level} is a level-run from level~2 on that starts with a kept function; it shows \emph{uptake} if it has a carried call.
\emph{Revised reuse} is a kept function redefined on a later level.
\Cref{fig:units} illustrates the units.

\noindent\textbf{What the model is told.}
Each turn's prompt lists the kept functions by signature only, for example: ``Your retained functions from earlier Python calls in this game: pieces(f), hud(f). These are your previous definitions, available to call directly. Their presence does not mean they are correct; revise them if new evidence contradicts their assumptions.''
Their bodies remain only in earlier turns of the conversation.
The system prompt adds: ``Carry forward supported knowledge as a starting hypothesis, while re-checking anything contradicted by new evidence.''

\noindent\textbf{Events.}
The frozen parser reads each transcript once and looks for four events:
a Python snippet, the \texttt{code} parameter of a \texttt{python} tool call;
a state line, \texttt{Current state: step N, level L.}, which sets the current level;
the retained-functions line, whose names form the kept table;
and a win marker.

\noindent\textbf{Per level.}
The functions kept at the start of a level are those on its first retained-functions line before its first snippet.
A snippet that does not parse as Python counts as a syntax error and is skipped.
A function is defined at the first level where a top-level \texttt{def} of its name appears; a kept function is redefined at a level when a snippet there defines it again.
A carried call is a call by name, found in the syntax tree, to a function that was kept at the start of the level, is not defined in the same snippet, and has not yet been redefined at that level.

\noindent\textbf{Counts.}
In the 50 game-runs, 4,335 Python snippets (12 with syntax errors) defined 1,956 functions.
Of these, 1,355 were kept at some point, 885 were eligible and 190 were reused (pooled share 0.215; U1 averages the per-game shares).
A function is kept at some point if it appears in any retained-functions line, and eligible if, in addition, it was defined before the last level the run reached.
It is reused if it has a carried call on some level.
U1's per-game share is reused over eligible, summed over passes (\cref{tab:funnel}).
The intervals of U1 and U2 are percentile intervals over 10,000 resamples of games; a resample in which the statistic is undefined is skipped.
Of the 885 eligible functions, 831 were still kept at the start of a later level.
The 601 defined functions (31\%) that are not among the 1,355 kept ones never appeared in a retained-functions line.

\noindent\textbf{Clearing of kept functions.}
Any of the following empties the whole kept table: a sandbox timeout (30~s), a start failure, a crash or an invalid response.
The model is then told that each function ``is no longer retained''.
This lowers U1 mechanically and can shift U2.
It is part of the measured agent, so the primary analysis keeps it, and T1 and T2 address it.

\noindent\textbf{Completed levels: parser against the harness log.}
On the measurement run the parser counts 209 completed levels, against 211 in the harness's own summary file.
Two of the 18 won game-runs won their last level inside a batch of actions, which the transcript records in a form the frozen parser does not recognise as a win, so it counts their last level as reached but not completed.
Eligibility, opportunity levels and uptake depend only on which levels were reached, and no level follows the last one, so U1, U2, T1 and T2 are unaffected.
The comparison of actions on completed S levels (\cref{app:descriptive}) can miss at most these two levels.
We keep the frozen outputs and report the difference here.

\noindent\textbf{Pilot validation.}
On the two pilot transcripts, which are excluded from all confirmatory statistics, the parser reproduces counts that had been obtained independently: 16 and 23 functions defined, 7 and 10 kept, 0 and 2 with a carried call, and 6 and 6 levels cleared.

\begin{table}[t]
  \centering
  \footnotesize
  \setlength{\tabcolsep}{5pt}
  \begin{tabular}{@{}lrrrrr@{}}
    \toprule
    Game & Defined & Kept & Eligible & Reused & Share \\
    \midrule
    \gameid{ar25} & 123 & 89  & 85  & 17 & 0.200 \\
    \gameid{bp35} & 20  & 12  & 7   & 5  & 0.714 \\
    \gameid{cd82} & 34  & 25  & 23  & 12 & 0.522 \\
    \gameid{cn04} & 165 & 128 & 82  & 9  & 0.110 \\
    \gameid{dc22} & 34  & 30  & 16  & 9  & 0.562 \\
    \gameid{ft09} & 19  & 11  & 7   & 3  & 0.429 \\
    \gameid{g50t} & 56  & 43  & 31  & 8  & 0.258 \\
    \gameid{ka59} & 103 & 79  & 68  & 2  & 0.029 \\
    \gameid{lf52} & 110 & 94  & 53  & 17 & 0.321 \\
    \gameid{lp85} & 115 & 45  & 38  & 9  & 0.237 \\
    \gameid{ls20} & 77  & 54  & 21  & 5  & 0.238 \\
    \gameid{m0r0} & 82  & 45  & 24  & 5  & 0.208 \\
    \gameid{r11l} & 94  & 49  & 35  & 18 & 0.514 \\
    \gameid{re86} & 59  & 42  & 31  & 8  & 0.258 \\
    \gameid{s5i5} & 48  & 38  & 27  & 0  & 0.000 \\
    \gameid{sb26} & 14  & 12  & 12  & 2  & 0.167 \\
    \gameid{sc25} & 24  & 21  & 16  & 6  & 0.375 \\
    \gameid{sk48} & 43  & 30  & 17  & 3  & 0.176 \\
    \gameid{sp80} & 118 & 84  & 24  & 3  & 0.125 \\
    \gameid{su15} & 91  & 76  & 23  & 4  & 0.174 \\
    \gameid{tn36} & 11  & 10  & 2   & 0  & 0.000 \\
    \gameid{tr87} & 184 & 137 & 113 & 23 & 0.204 \\
    \gameid{tu93} & 226 & 111 & 60  & 8  & 0.133 \\
    \gameid{vc33} & 62  & 50  & 43  & 6  & 0.140 \\
    \gameid{wa30} & 44  & 40  & 27  & 8  & 0.296 \\
    \midrule
    All  & 1,956 & 1,355 & 885 & 190 & 0.256 \\
    \bottomrule
  \end{tabular}
  \caption{Reuse funnel per game in the measurement run, summed over the two passes.
  ``Kept'' counts functions ever listed as retained.
  Share is reused over eligible; U1 is the mean of this column (last row).}
  \label{tab:funnel}
\end{table}

\section{Descriptive results}
\label{app:descriptive}

These rates are descriptive. The registered U2 pools levels. For a post hoc comparison by position and function count, see \cref{app:strata}.

\noindent\textbf{Uptake by label and position.}
\Cref{tab:uptake} gives uptake on opportunity levels.
The 50 game-runs reached 193 levels from level~2 on, and 179 of them (93\%) started with at least one kept function.
Uptake was 0.772 on S levels (79), 0.779 on N (68) and 0.594 on V (32).
Under the four fixed-prompt label sets of \movedref, uptake on V is 0.730, 0.686, 0.742 and 0.679 (63, 51, 89 and 81 level-runs, in the order of \cref{tab:ablation}).
By position it rose from 0.697 on levels 2--3 (76) to 0.738 in the middle (61) and 0.833 on the last two levels (42).
A kept function was redefined on 9.5\% of opportunity levels.
The last two levels hold the most score weight and have the highest uptake, but fewer game-runs reach them.
Eighteen of the 50 game-runs won their game.

\begin{table}[t]
  \centering
  \footnotesize
  \setlength{\tabcolsep}{6pt}
  \begin{tabular}{@{}llrr@{}}
    \toprule
    Split & Group & Levels & Uptake \\
    \midrule
    Label    & S               & 79 & 0.772 \\
             & V               & 32 & 0.594 \\
             & N               & 68 & 0.779 \\
    \midrule
    Position & levels 2--3     & 76 & 0.697 \\
             & middle          & 61 & 0.738 \\
             & last two levels & 42 & 0.833 \\
    \bottomrule
  \end{tabular}
  \caption{Uptake on the 179 opportunity levels of the measurement run, over both passes.}
  \label{tab:uptake}
\end{table}

\noindent\textbf{Clearing.}
Of the 4,335 calls, 27 timed out, and each timeout emptied the kept table; 94\% of eligible functions survived to a later level.
The request logs record exactly these 27 infrastructure errors, game-run by game-run, each followed by the ``no longer retained'' notice, and no silent clearing was found.
Clearings per 100 Python calls were 0 on first levels (0 of 884 calls), 1.27 on S (17 of 1,340), 0.42 on V (2 of 480) and 0.49 on N (8 of 1,631).
Opportunity levels with a clearing were 13\% of S (10 of 79), 6\% of V (2 of 32) and 10\% of N (7 of 68).
These two frequency measures were specified after related data had been seen: a pooled clearing census on other runs existed before the analysis was frozen.

\noindent\textbf{Actions on S levels.}
On completed S levels, levels with uptake took more actions than levels without: the approximate action count had a median of 28.5 on levels with uptake (40 levels) and 19 on levels without (15 levels).
This registered comparison is confounded, since harder or longer levels may simply call for more tools, so it does not tell whether reuse saves or costs actions.

\noindent\textbf{Cases.}
Three levels show what the counts look like in play.
We drew them by a fixed rule before reading them: the 50 game-runs were shuffled with a fixed seed, and for each type we took the first game-run in that order with a qualifying level, and its lowest qualifying level.
\begin{itemize}
  \item \emph{An S level with a carried call} (ar25, second pass, level~6).
  The level has both mirror axes and only known pieces.
  The agent started it with 24 kept functions.
  Its first snippet printed the board segmentation and called \fn{whites(f)}, written on level~5 to locate single-pixel white markers; later snippets called it again after each action to see which band or piece was charged.
  It also wrote new helpers.
  The level took 17 snippets and about 64 actions.
  The carried function served as a measuring instrument, not as a solver.
  \item \emph{An S level without one} (ar25, second pass, level~2).
  Same piece types as level~1 and a vertical dotted axis.
  Three functions were kept from level~1, and the agent called none of them.
  It wrote a new helper that reads the same three colours as a kept one, but within fixed board regions, and finished the level in 9 snippets and about 13 actions.
  Under our definition this is non-uptake, although the new helper redoes the old one's job: the rewriting that Wu~\etal~\cite{wu2026tracing} describe.
  \item \emph{An N level where a kept function was rewritten} (m0r0, first pass, level~5).
  Coloured bars appear for the first time.
  Of 17 kept functions, the agent called one, written on level~1 to count white cells in the top and bottom rows, and redefined another, a movement model that no longer held.
  The level was completed in about 51 actions.
  We count the replacement as revised reuse; the level counts as uptake only because of the one carried call.
\end{itemize}

\section{Parent-configuration replication}
\label{app:parent}

The parent configuration is the public harness without the two additions of the measured configuration: a solved-level memory rule taken from a public fork~\cite{lalalia2026franzen}, and a startup keep-alive.
The data are the harness author's own public runs, 25 games $\times$ 4 passes; 24 games have data, because one game never passed level~1.
The analysis was pre-registered and ran once, with the same frozen code.
The request-log rules and the transcript rules agree on all 100 game-runs, and no silent clearing was found.
About a quarter of the kept functions are ever reused on a later level, and the data neither show nor exclude a preference for S levels (\cref{tab:measures}).
Both verdicts match the measurement run.
The two runs share the 25 games, the labels and the parser, so they are not independent samples, and the configurations differ; what repeats is the pair of verdicts.
The registered S-level action counts point the same way as in the measurement run: a median of 29 approximate actions on completed S levels with uptake (85 levels) and 19 without (21 levels).

\section{Precision of U2}
\label{app:noise}

Read as a normal interval, U2's interval corresponds to a standard error of about 0.078 for the measured configuration, which gives 80\% power for a true \SmN{} difference of about 19 points.
With no true difference, the frozen rules would return ``no meaningful selectivity'' about 31\% of the time and ``inconclusive'' about 59\% of the time.
The parent configuration, with four passes, has a standard error of about 0.048 and reaches 80\% power at about 12 points.
These calculations are post hoc.

\section{Reproduction}
\label{app:release}

The registered analysis used only Python's standard library. We rebuilt per-level units from sealed transcripts and labels, computed U1 and U2, and checked clearings against request logs (T1, T2). A separate rerun matched the SHA-256 hashes of all three outputs.
One audit script computes \kap{}. Another verifies the frozen result before recomputing U2 with alternative labels.
We used Python~3.12.14 and NumPy~2.5.4 for \cref{app:strata}.

\noindent\textbf{Availability.}
\Cref{tab:pergame-labels} lists all 158 original labels. The registration files, analysis code and full audit records are not included in this preprint.

\section{Third-party assets and licences}
\label{app:assets}

\noindent\textbf{Games and frames.}
The ARC-AGI-3 games are the work of the ARC Prize Foundation~\cite{arc3report}.
We used the 25 public games as distributed with the data of the ARC Prize 2026 competition, which the competition rules place under the Apache~2.0 licence, and loaded them with the Foundation's engine (arcengine~0.9.3, MIT licence).
The frames in \cref{fig:frames,fig:examples} and on the two audit pages are our renderings of these games.
They show the games' own graphics, changed only by cropping and scaling and, on the second audit page, by muted colours.
We reproduce them under that licence, and the rights in the games stay with their creators.

\noindent\textbf{Agent code and runs.}
The harness is Franzen's public Milestone~2 solution~\cite{franzen2026m2}, released under Apache~2.0, which builds on the Duck harness of Tufa Labs~\cite{tufa2026duck}.
The solved-level memory rule of the measured configuration comes from a public notebook of another participant~\cite{lalalia2026franzen}.
The parent-configuration data are the public outputs of Franzen's own runs; we analysed them as published and do not redistribute them.

\noindent\textbf{Models.}
The measured model, Qwen3.8-Flash-Next, ran from publicly available 4-bit quantised weights, which carry the Qwen Community License; we do not redistribute any weights.
The two annotating models, Claude Opus~5.5 (Anthropic) and GPT-6.2-Sol (OpenAI), were used through their providers' own clients under the providers' terms of service.

\noindent\textbf{This paper.}
The authors license their original text, tables and figures in this preprint under CC~BY~4.0.
That licence does not extend to the third-party material named above, which keeps its own terms.

\section{Use of AI tools}
\label{app:ai}

During the preparation of this work the authors used AI coding agents (Anthropic's Claude Code and OpenAI's Codex) to assist with code development, experiments and writing.
The authors directed the project, made the decisions on experiments and compute, and take full responsibility for the content.
The AI annotators (the first model, the second model and the reruns of \movedref) are part of the method and are described there; the five human annotators of the audit are authors.

\clearpage
\section{Examples at the S/V and V/N boundaries}
\label{app:examples}

\noindent\textbf{A proposed rule for future audits.}
Compare each opening with all earlier openings of the same game. Ask what has changed and point to a visible feature that supports the judgement.
We chose the examples in \cref{fig:examples} after seeing the labels.
The labels are unchanged. A new blind audit could test whether the rule improves agreement.

\smallskip
\noindent\begin{minipage}{\linewidth}
  \captionsetup{type=figure}\centering
  \newcommand{\boardrow}[5]{\hbox to \linewidth{\scriptsize
    \makebox[.195\linewidth]{#1}\hfil\makebox[.195\linewidth]{#2}\hfil
    \makebox[.195\linewidth]{#3}\hfil\makebox[.195\linewidth]{#4}\hfil
    \makebox[.195\linewidth]{#5}}}
  \boardrow{\textbf{AR25 L1}}{\textbf{L2}}{\textbf{L3}}{\textbf{L4}}{\textbf{L5}}
  \vspace{2pt}
  \includegraphics[width=\linewidth,trim=0 0 800 14,clip]{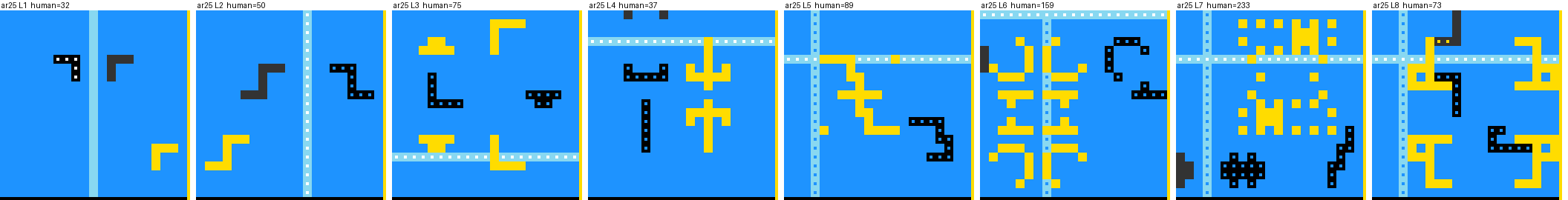}\par
  \boardrow{Baseline}{5 S}{5 V}{5 S}{5 V}
  \vspace{6pt}
  \boardrow{\textbf{LS20 L3}}{\textbf{L4}}{\textbf{L5}}{\textbf{L6}}{\textbf{L7}}
  \vspace{2pt}
  \includegraphics[width=\linewidth,trim=528 0 0 0,clip]{fig/ls20_levels.png}\par
  \boardrow{5 N}{1 S, 2 V, 2 N}{2 S, 2 V, 1 N}{1 S, 4 V}{5 N}
  \caption{Opening grids with counts from the five model label sets. For example, two sets assign S, two V and one N to LS20 level~5. Level~1 is the baseline. Game graphics by the ARC Prize Foundation, Apache~2.0 (\cref{app:assets}).}
  \label{fig:examples}
\end{minipage}
\smallskip

\noindent\textbf{S or V?}
Use S when familiar elements change only in layout, count or parameters.
Use V when familiar elements form a new relation that could change how they are used.
In AR25 the vertical guide moves between levels~1 and~2 (S).
The guide first appears horizontally at level~3 (V).
At level~4, that orientation has a precedent (S).
Level~5 combines both orientations for the first time (V).

\noindent\textbf{V or N?}
For N, identify a new element type or global condition and state the visible evidence.
In LS20 the framed marker changes both colour and shape at level~5. Red is new for this marker, but already appears in the status bar (\cref{fig:frames}).
A recoloured marker with the same role would still qualify as S.
At level~6, red and blue markers appear together for the first time.
A new relation between them would support V, while an increase in count alone would support S.
Three human annotators chose S and two chose V.
At level~7, a circular window restricts visibility. This supplies evidence for a new global condition (N). A rearranged maze with unchanged visibility would lack this evidence.
Three annotators chose N and two chose V.

\noindent\textbf{Colour as a cue.}
All five model label sets assign S to VC33 level~2, which introduces green, and N to LS20 level~7, which adds no colour. A new palette entry is thus neither necessary nor sufficient for an N label in these data.
When a role is unclear from the image, record the ambiguity and the competing interpretations.

\newpage
\section{Uptake by position and function count}
\label{app:strata}

\noindent\textbf{Why stratify?}
Uptake rises on later levels (\cref{tab:uptake}).
With the original labels, levels~2--3 account for 38 of 68 N opportunities but only 18 of 79 S opportunities (\cref{tab:position}).
How does the gap change when we account for position and the number of functions available at the start?
This post hoc analysis uses the full data, including SC25, and leaves the registered U2 unchanged.

\smallskip
\noindent\begin{minipage}{\linewidth}
  \captionsetup{type=table}\centering\footnotesize
  \begin{tabular*}{\linewidth}{@{\extracolsep{\fill}}lrrr@{}}
    \toprule
    Level position & S uptake & N uptake & \SmN{} (points)\\
    \midrule
    Levels 2--3 & 15/18 & 28/38 & $+9.6$\\
    Middle & 24/34 & 17/22 & $-6.7$\\
    Last two & 22/27 & 8/8 & $-18.5$\\
    \bottomrule
  \end{tabular*}
  \caption{Level-runs with uptake divided by opportunities, using the original labels and measured configuration.}
  \label{tab:position}
\end{minipage}
\smallskip

\noindent\textbf{Method.}
We grouped levels~2--3 first, then the last two levels in each game, and placed the rest in the middle band.
For the joint comparison we split each band by the number of kept functions (1--4, 5--8 or at least 9).
We averaged within-stratum \SmN{} uptake differences with weights proportional to $n_S n_N/(n_S+n_N)$, where $n_S$ and $n_N$ count level-runs. Only strata with both labels contributed.
We resampled whole games 10,000 times with replacement, keeping all runs together and recomputing eligible strata and weights in each draw.
We report the 5th and 95th percentiles (seed 20261214).

\smallskip
\noindent\begin{minipage}{\linewidth}
  \captionsetup{type=table}\centering\footnotesize
  \setlength{\tabcolsep}{2pt}
  \begin{tabular*}{\linewidth}{@{\extracolsep{\fill}}lrrrrr@{}}
  \toprule
  Label set & Used & Pooled & Pos. & Joint & 90\% interval\\
  \midrule
Original & 147/147 & $-0.7$ & $-2.7$ & $-3.3$ & $[-13.3,+10.5]$ \\
Opus + hints & 116/116 & $0.0$ & $-2.6$ & $-3.5$ & $[-16.2,+13.2]$ \\
Opus frames & 128/128 & $+7.5$ & $+4.0$ & $+2.8$ & $[-7.8,+16.7]$ \\
GPT + hints & 89/90 & $+3.2$ & $+2.0$ & $+3.1$ & $[-12.2,+23.7]$ \\
GPT frames & 97/98 & $+6.7$ & $+4.5$ & $+1.3$ & $[-11.8,+16.4]$ \\
  \midrule
Parent & 289/289 & $+4.2$ & $-0.3$ & $-1.8$ & $[-9.8,+5.8]$ \\
  \bottomrule
  \end{tabular*}
  \caption{Uptake differences (\SmN{}, percentage points). Used shows joint/pooled sample sizes. Pos.\ adjusts for position. Joint adds function count and is shown with its 90\% interval. The first five rows use the measured configuration (\cref{tab:ablation}). The last row uses the parent configuration with the original labels.}
  \label{tab:adjusted}
\end{minipage}
\smallskip

\noindent\textbf{Interpretation.}
With the original labels, adjusting for position alone gave $-2.7$ points $[-14.5,+11.2]$. The joint estimate was $-3.3$ points, a change of $-2.5$ from the pooled estimate (paired 90\% interval $[-8.3,+4.4]$).
All five joint intervals for the measured configuration include both 0 and $+10$ points (\cref{tab:adjusted}).
Each GPT label set lost one N case because its stratum (last two levels, 1--4 functions) had no S case.
The parent estimate changes sign, but its joint interval also includes zero.
Earlier play affects both progress and available functions, so we cannot isolate the effect of novelty.

\end{document}